\documentclass[conference]{IEEEtran}
\IEEEoverridecommandlockouts
\usepackage[T1]{fontenc}
\usepackage{times}

\usepackage[numbers]{natbib}
\usepackage{multicol}
\usepackage[bookmarks=true]{hyperref}
\usepackage{graphicx}
\usepackage{booktabs}
\usepackage{tabularx}
\usepackage{array}
\usepackage{multirow}
\usepackage{amsmath}
\usepackage{amssymb}
\usepackage{xcolor}
\usepackage{iftex}
\usepackage{capt-of}
\usepackage{algorithm}
\usepackage[noend]{algpseudocode}

\ifPDFTeX
\fi

\newcommand{\sysname}{STARS*}
\newcolumntype{Y}{>{\raggedright\arraybackslash}X}

\begin{document}

\title{STARS$^*$: Staged Agentic Robotic Disassembly System with a Self-Improving Frontier Model}

\author{Chang Liu, Sibo Tian, Jiuzhou Lei, Xiao Liang, and Minghui Zheng$^{\dagger}$\\
{\normalsize Texas A\&M University}\\
{\normalsize Corresponding Author $\dagger$: mhzheng@tamu.edu}
\thanks{This work was partially supported by the U.S. National Science Foundation under Grant Nos. 2422826 and 2527316. Portions of this research were conducted with the advanced computing resources provided by Texas A\&M High Performance Research Computing.}
}

\makeatletter
\let\stars@maketitle\@maketitle
\renewcommand{\@maketitle}{\stars@maketitle
  \begin{center}
  {\normalsize\bfseries\color{blue} Project website: \href{https://stars-disassembly.github.io}{https://stars-disassembly.github.io}}\\[1.2ex]
  \includegraphics[width=\textwidth]{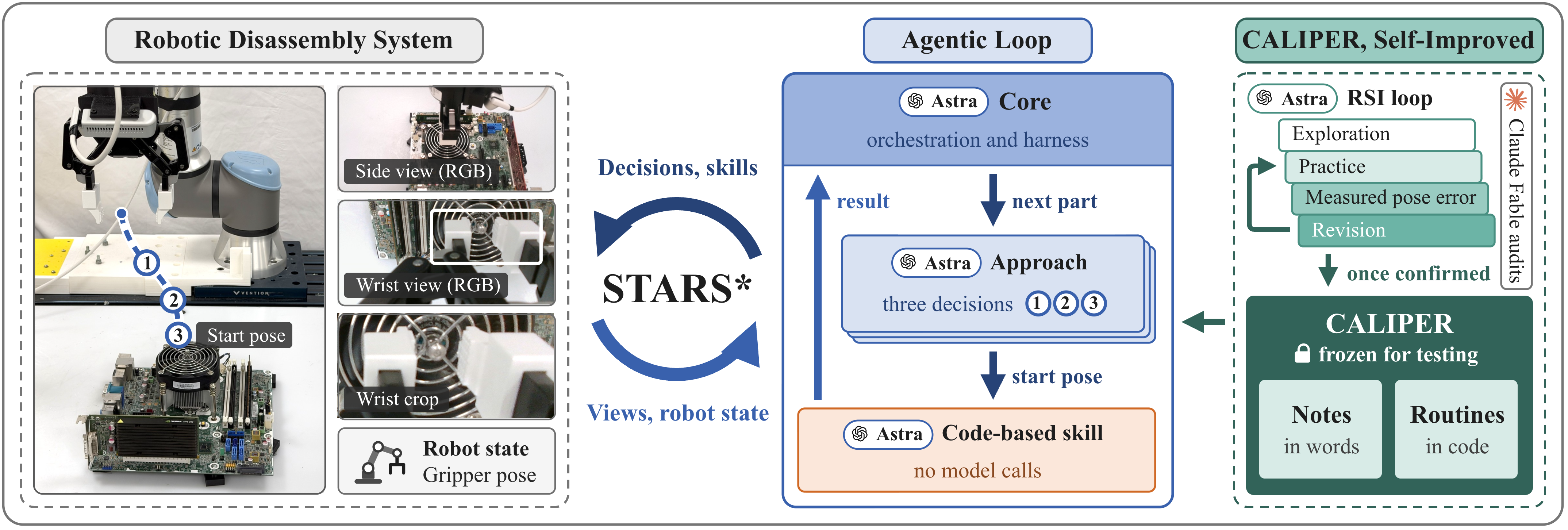}
  \setcounter{figure}{0}%
  \captionof{figure}{\textbf{Overview of \sysname{}.} One frontier model with fixed weights, GPT-6.2 Astra, carries out the disassembly from RGB views and the robot state, with no depth, camera calibration, or force sensing. The core Astra assigns each part to a new Astra, which reads CALIPER, a library of notes and routines, and has three decisions (circled) to reach the start pose. A code-based skill then removes and sorts the part without a model call, and the core Astra checks the result. The model wrote CALIPER in a recursive self-improvement (RSI) loop on one source board and revised it from measured pose errors. A second frontier model, Claude Fable 5.2, audited this process before CALIPER was frozen for testing.}
  \label{fig:story}
  \end{center}}
\makeatother

\maketitle

\begin{abstract}
Robotic manipulation in industrial practice, such as disassembly of end-of-life (EoL) products, must handle product variation and perform precise, contact-rich operations. Vision-language-action (VLA) policies perform well in familiar scenes, but they generalize poorly to unseen products and configurations. While frontier models such as GPT-6.2 Astra can generalize and control robots directly, they are slow, costly, and inaccurate for high-precision tasks. Recent work uses frontier models to harness other post-trained policies or applies recursive self-improvement (RSI) to advance direct control, but mainly on daily-life tasks in simulation and with multimodal information, such as depth and force sensing. We introduce STARS*, a staged agentic system that brings this self-improvement directly to precise manipulation in an industrial task, motherboard disassembly on a real robot, without simulation. Practicing on one source board, STARS* uses GPT-6.2 Astra to progressively write and recursively revise a library of notes in words and routines in code. The library builds spatial understanding from only RGB views and the robot state, guided by measured pose errors, while the contact-rich code-based skill for each component kind is generated from one human demonstration. Claude Fable 5.2 audits the whole RSI process for information leakage before the library is frozen. A new Astra with the frozen library then brings the gripper to the start pose of the code-based skill within millimeter tolerances. STARS* reaches the start pose in 100\% of approaches on the source board and in 64.6\% on five unseen boards, while spending 50\% fewer tokens per successful task than direct control by the same model.
\end{abstract}

\IEEEpeerreviewmaketitle

\begin{figure*}[t]
  \centering
  \includegraphics[width=\textwidth]{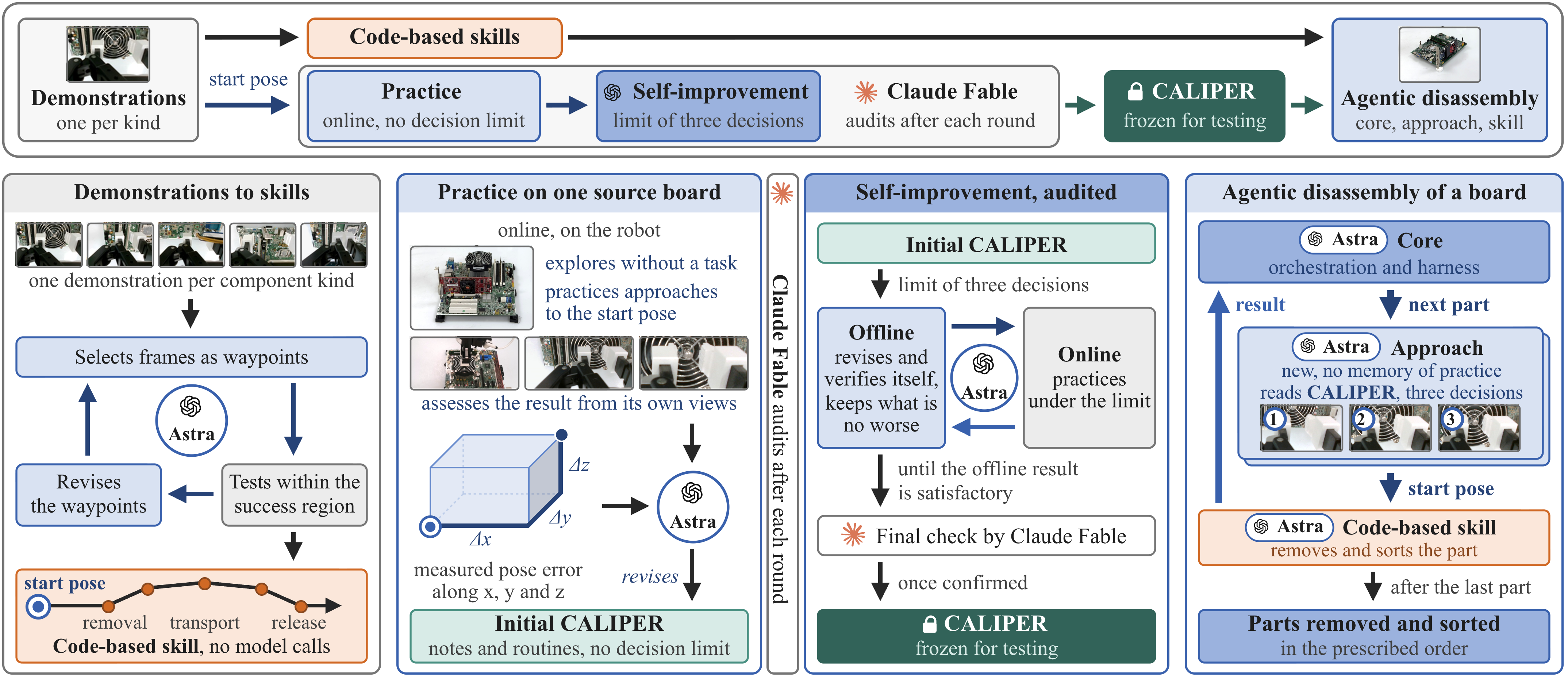}
  \caption{\textbf{How \sysname{} is built and used.} Top, the chain from demonstrations to the disassembly of a board. Bottom, its four modules. \emph{Demonstrations to skills.} The model turns one demonstration per component kind into a code-based skill, tested within the success region. \emph{Practice on one source board.} Through online exploration and practice with measured pose errors, the model writes the initial CALIPER. \emph{Self-improvement, audited.} Under a limit of three decisions, offline updates and online practice alternate. Claude Fable 5.2 audits every round, and CALIPER is frozen after its final check. \emph{Agentic disassembly of a board.} The loop of Fig.~\ref{fig:story} repeats for each listed part, with a new Astra reading the frozen CALIPER.}
  \label{fig:arch}
\end{figure*}

\section{Introduction}
Automation in industrial practice relies on robotic systems to execute defined procedures reliably, precisely, and efficiently. Compared with product manufacturing, disassembly of end-of-life (EoL) products remains challenging due to uncertainty in condition and configuration variability. While disassembly manipulation also follows standard operating procedures (SOPs), real-time decision-making and precise initiation of SOP manipulation on the correct components in diverse products remain key bottlenecks in current robotic disassembly systems. The contact-rich motion of an SOP is fixed and repeatable, but it succeeds only when it starts close enough to the required start pose on the part. Because this pose changes with the product and its placement, current practice still relies heavily on human expertise to generalize disassembly operations among various EoL products, which is labor-intensive and cannot keep pace with the escalating number of EoL products~\cite{liu2026raise, liu2027transforming}. Traditional pipelines perform detection, planning, and robotic execution sequentially. However, they are difficult to generalize to unseen components, and errors may accumulate. 

Recent vision-language-action (VLA) policies directly map perception and language instructions to robot actions end-to-end~\cite {intelligence2025pi_}, showing strong generalization and promising real-world performance on daily-life tasks after training on large-scale datasets~\cite{khazatsky2024droid}. However, directly adapting them to EoL desktop disassembly practice~\cite{liu2026vision} leads to a low success rate. Agentic systems that combine code-based skills inspired by SOP with VLA policies for the approach~\cite{liu2026self} and post-training VLA policies from rollout experience with human corrections~\cite{liu2026pacer} significantly improve success rates for automating disassembly tasks, but these approaches still struggle to generalize across different orientations, let alone across motherboards with different configurations. 

Frontier models, such as GPT-6.2 Astra and Claude Fable 5.2, are general-purpose multimodal models that have shown strong generalization capability~\cite{liu2026dataset} and emergent performance in directly controlling robots through perception, understanding, and tool-use capabilities to complete complex tasks across different scenes~\cite{zhang2026unexpected,team2026systematically,zhou2026large}. A frontier model that controls a robot in this way, without robot-specific training, is called a robot-use agent (RUA)~\cite{wang2026justrua}. However, direct control by an RUA can lead to inaccurate final motions, lost progress in long-horizon tasks, and high token costs~\cite{zhang2026unexpected,team2026systematically,zhou2026large}.

To address these limitations, recent work moves beyond direct control along two lines. Code as policies allows the model to write control programs that compose perception modules and motion primitives~\cite{liang2022code, lu2026aspire}. However, such programs are typically executed without the model in the loop~\cite{chen2026agentic}, and thus only cover the variations anticipated when they were written. Harness engineering instead keeps the model in the control loop for agentic execution. It further strengthens the model either by calling post-trained policies, such as VLAs, as tools~\cite{yao2026profiling} or by recursive self-improvement (RSI), in which the model revises its own memory, tools, or skills from experience without updating its weights~\cite{tian2026physevo,wang2026pyrua,yao2026review,lou2026know}. The former still depends on how well the called policy generalizes, whereas the latter allows the model to improve from the task itself. However, these approaches have mainly been demonstrated in simulation or on tabletop tasks, often with additional information such as depth, camera calibration, or force sensing~\cite{shan2026contact}, and it remains unclear whether they can meet industrial demands for millimeter-level precision, efficient execution, and generalization to unseen products. This motivates us to ask: \emph{can we directly use a frontier model for its ability to generalize to unseen products, and apply RSI on a real industrial task, learning only from RGB views and measured pose errors, to make this generalization precise?}

To answer this question, we introduce \sysname{}, a staged agentic system for disassembling desktop motherboards on a real robot (Fig.~\ref{fig:story}). GPT-6.2 Astra is the core of this system and handles both the orchestration of the long-horizon task and the robot control utilizing only RGB views and the robot state. We first use Astra to generate a code-based skill for each component kind from one teleoperated demonstration that serves as the contact-rich SOP, and test the skill on the robot until it reliably removes and sorts the part from a success region around the start pose. Astra then learns to reach this success region precisely on a single source board. It explores the workspace and progressively practices reaching the region, writing its experience in CALIPER, a library with notes in words and routines in code that records spatial understanding and robotic movement. Using the initial CALIPER, it compares the measured final pose error with the success region and recursively revises CALIPER until it reaches the region reliably and precisely within three decisions. We use Claude Fable 5.2 to audit the entire RSI process under a strict protocol to ensure CALIPER contains no leaked position information, and we freeze CALIPER once Fable confirms the final version. In the experiment, the core Astra observes the board randomly placed on the table and plans the task. For each part, it gives the task description and the frozen CALIPER to a new Astra, which controls the robot to reach the success region in three decisions and starts the code-based skill to complete disassembly and sorting. The results are reported to the core Astra until all parts have been disassembled. In this way, \sysname{} combines the generalization of the frontier model, the precision of CALIPER, and the reliability of code-based skills in one agentic loop.

We make the following contributions.
\begin{itemize}
    \item \sysname{} is a staged agentic system for industrial disassembly, in which one frontier model orchestrates the disassembly of a whole board and controls a real robot from RGB views and the robot state, while code-based skills perform the contact-rich manipulation.
    \item Through audited RSI on a single source board, the model writes CALIPER with measured pose errors as feedback. CALIPER records how to measure and move with the robot and its cameras, which allows a new Astra to use it directly on unseen boards.
    \item We combine online and offline RSI to raise the overall approach success rate. Online practice updates and adjusts CALIPER on the robot, while offline updates from recorded trials keep its earlier performance and compress each approach to three decisions.
\end{itemize}

To ensure a precision-centric comparison, we set a strict success region for each component kind on several test boards (Table~\ref{tab:boards}). We evaluate \sysname{} on the source board at a new placement and on five unseen boards, against two baselines built on the same model. Direct Control works without CALIPER, and in Harness with $\pi_{0.5}$ a VLA fine-tuned on the source board completes each approach. In our experiments, \sysname{} reaches the success region in 100\% of approaches on the source board and in 64.6\% across five unseen boards, against at most 18\% for the two baselines, while using 94\% less time and 50\% fewer tokens per successful task than Direct Control.

\section{Related Work}\label{sec:related}

\textbf{Code as policies.} Code as policies allows a language model to write robot code that composes perception modules and motion primitives into a control program~\cite{liang2022code}. However, the original programs are synthesized before execution, and the model is no longer involved at test time~\cite{chen2026agentic}. This restricts them to the variations anticipated in advance. ASPIRE further allows a coding agent to refine such programs from real-robot trials on top of a perception and planning stack~\cite{lu2026aspire}. This line of work still relies on privileged inputs such as metric depth, camera parameters, or separate perception models~\cite{yao2026review}.

\textbf{Agentic execution in a harness.} Instead of writing a program in advance, a frontier model can stay in the control loop and command the robot directly as an RUA~\cite{wang2026justrua}. This direct control transfers to unfamiliar objects and scenes, but it still suffers from inaccurate motions, lost progress, and high latency~\cite{zhang2026unexpected,team2026systematically,team2026has,zhou2026large,chen2026agentic}. To overcome this, a harness provides the model with the prompts, observations, and tools to plan the task, monitor progress, and recover from errors in a closed loop. These tools can also include a frozen VLA or a world-action model, as profiled on EBench~\cite{gao2026ebench,yao2026profiling}. Auriga instead provides depth and point clouds computed from calibrated multi-view RGB, together with motion previews~\cite{wang2026auriga}. Both Auriga and the harness with a policy on EBench are evaluated only in simulation. On real robots, Contact Harness performs contact-rich tasks such as connector insertion by relying on real-time force feedback~\cite{shan2026contact}.

\textbf{Recursive self-improvement.} Beyond the tools it is given, a model with fixed weights can revise its own memory, tools, or skills from its trials. On real robots, such physical RSI relies on geometric information beyond the RGB views. PhysEvo revises tools and skills given known camera and robot geometry~\cite{tian2026physevo}, while PyRUA-REAL and KnowBody use depth to revise a shared skill library~\cite{wang2026pyrua} and to fit a body model~\cite{lou2026know}, respectively. In simulation, the model instead learns from the outcome of each episode. AMP1 adds a persistent memory to direct control with the benchmark's binary reward as feedback~\cite{chen2026agentic}, and SimplEvo writes a text memory from RGB views, the robot state, and the success and score of each episode, and leaves verified memory updates and token-efficient deployment on physical robots to future work~\cite{yao2026review}.

\section{\sysname{}}\label{sec:method}

\subsection{Problem statement}\label{sec:problem}
We consider the disassembly of a desktop motherboard $b$ with $N_b$ parts $p_i$, $i=1,\dots,N_b$, each of a component kind $c(i)$ among CPU fans, RAM modules, connectors, graphics cards, and CPUs. The parts must be removed in a prescribed order of kinds and sorted to the place assigned to each kind. The board may be unseen, its placement (position and orientation) in the workspace varies, and the number and locations of its parts differ across boards. The disassembly of each part has two phases. The approach brings the open gripper to the start pose of the part, and the contact-rich manipulation then removes and sorts the part by the SOP of its kind. Since the SOP of a component kind is fixed, a code-based skill inspired by it executes this manipulation repeatably, precisely, and quickly. The start pose, in contrast, changes with the board and its placement, so the frontier model $F_\theta$, GPT-6.2 Astra with fixed weights $\theta$, handles this variation and determines where each skill begins.

We start with the contact-rich phase of kind $c$, because the approach must end where its code-based skill $S_c$ can start. For each kind, the SOP is given by one recorded demonstration $D_c$, which a human operator teaches by teleoperation on one part, from the start pose until the part is released at the sorting place. The operator also sets the success region $\mathcal{R}_c$ from the physical clearance of the part around the start pose. Table~\ref{tab:boards} gives the bounds of $\mathcal{R}_c$ along the jaw opening ($x$), across it ($y$), and vertically ($z$). From the single demonstration $D_c$, the model must write a skill that succeeds from every pose in $\mathcal{R}_c$. It therefore tests the skill repeatedly on the robot from poses in this region and revises it from the results,
\begin{equation}\label{eq:skill}
S_c^{j+1} = F_\theta\left(S_c^{j},\,D_c,\,\mathcal{T}_c^{j}\right),
\end{equation}
where $S_c^{0}$ is written from $D_c$ and $\mathcal{T}_c^{j}$ are the results of the tests of $S_c^{j}$. It repeats this process until the skill succeeds in 100\% of the tests within the region,
\begin{equation}\label{eq:skillgoal}
\sigma\left(S_c,\,e\right)=1 \quad \text{for all } e\in\mathcal{R}_c,
\end{equation}
where $\sigma(S_c,e)\in\{0,1\}$ indicates whether $S_c$, started with the open gripper at an offset $e$ from the start pose of a part, removes and sorts the part.

The same model also carries out the approach, which must end in this region. At decision step $t$, the model observes $o_t=(I_t,q_t)$, where $I_t$ are the RGB views of the side and wrist cameras and $q_t$ is the robot state given by the measured pose of the gripper. Without a demonstration of the approach, a goal pose, depth, camera calibration, or force sensing, the model outputs
\begin{equation}\label{eq:action}
a_t = F_\theta\left(\ell_i,\,\mathcal{C},\,o_{\le t},\,a_{<t}\right),
\end{equation}
where $\ell_i$ is the task description for part $p_i$, $\mathcal{C}$ is CALIPER, the library of notes and routines, and $o_{\le t}$ and $a_{<t}$ are the observations and decisions up to this step. A decision $a_t$ commands a move of the gripper in the base axes, calls a routine of $\mathcal{C}$, or declares that the start pose has been reached. The approach to $p_i$ takes $T_i$ decisions and ends with the pose error $e_i$, the measured offset of the gripper along each axis from the reference start pose $G_i$, which a human operator teaches for each part on each board. The approach succeeds when $e_i\in\mathcal{R}_{c(i)}$, judged with the bounds relaxed by 0.5\,mm, and a part is considered disassembled when the skill then removes and sorts it.

CALIPER is obtained by RSI on a single source board $b_0$. At iteration $k$, the same model acts as the update operator $U_\theta$. It revises CALIPER from the evidence $E^{k}$, which comprises the views, the decisions, and the measured pose errors of its own trials on $b_0$,
\begin{equation}\label{eq:update}
\mathcal{C}^{k+1} = U_\theta\left(\mathcal{C}^{k},\,E^{k}\right),
\end{equation}
and a second frontier model, Claude Fable 5.2, audits the process and CALIPER after each round for leaked positions or depths of the parts on $b_0$. After the final check, CALIPER is frozen as $\mathcal{C}^{*}$ and used by a new Astra on unseen boards and placements $b\sim\mathcal{B}$ without further learning or calibration. Our goal is to obtain from $b_0$ a library $\mathcal{C}^{*}$ that maximizes the expected approach success on unseen boards,
\begin{equation}\label{eq:objective}
J(\mathcal{C}^{*}) = \mathbb{E}_{b\sim\mathcal{B}}\Big[\frac{1}{N_b}\sum_{i=1}^{N_b}\mathbf{1}\big[e_i\in\mathcal{R}_{c(i)}\big]\Big],
\end{equation}
under a limit of $T_i\le K$ decisions per part, where we set $K=3$ to reduce the time and token cost.

GPT-6.2 Astra itself produces the code-based skills and CALIPER (Fig.~\ref{fig:arch}). Algorithm~\ref{alg:stars} summarizes the full procedure.

\begin{algorithm}[t]
\caption{\sysname{}, from the demonstrations to the disassembly of a board}\label{alg:stars}
\small
\begin{algorithmic}[1]
\Require model $F_\theta$ (Astra), auditor (Claude Fable 5.2), source board $b_0$, demonstrations $D_c$, success regions $\mathcal{R}_c$, limit $K$
\Ensure skills $S_c$, frozen CALIPER $\mathcal{C}^{*}$
\Statex \textbf{Demonstrations to skills}
\For{each component kind $c$}
  \State $F_\theta$ writes $S_c^{0}$ from $D_c$\label{alg:skill}
  \State $F_\theta$ tests and revises $S_c$ on the robot by \eqref{eq:skill} until \eqref{eq:skillgoal} holds\label{alg:skilltest}
\EndFor
\Statex \textbf{Practice on the source board $b_0$}
\State $F_\theta$ explores without a task and writes the task descriptions\label{alg:explore}
\State Online practice with no limit on decisions gives $\mathcal{C}^{0}$ by \eqref{eq:update}\label{alg:initial}
\Statex \textbf{Self-improvement, audited}
\Repeat \Comment{limit of $K$ decisions}
  \For{each component kind $c$} \Comment{offline}
    \State $F_\theta$ revises the section of $c$ from recorded trials by \eqref{eq:update}\label{alg:offline}
    \State A new Astra replays the trials with the revision\label{alg:replay}
    \State Keep the revision only if the replays are no worse on earlier trials and better on new ones\label{alg:keep}
  \EndFor
  \State The auditor checks $\mathcal{C}$ and how it was produced\label{alg:audit}
  \State Online practice revises $\mathcal{C}$ by \eqref{eq:update}\label{alg:practice}
  \State The auditor checks the revised $\mathcal{C}$\label{alg:audit2}
\Until{the offline result is satisfactory and the online tests pass}
\State A human operator freezes $\mathcal{C}^{*}$ after the auditor's final check\label{alg:freeze}
\Statex \textbf{Agentic disassembly of a board $b$}
\State The core Astra lists the parts and aligns the gripper with $b$\label{alg:core}
\For{each part $p_i$ of the list}
  \State A new Astra with $\mathcal{C}^{*}$ approaches $p_i$ by \eqref{eq:action}, $T_i\le K$\label{alg:approach}
  \State $S_{c(i)}$ removes and sorts $p_i$ from the final pose of the approach\label{alg:execute}
  \State The core Astra checks the result views\label{alg:check}
\EndFor
\end{algorithmic}
\end{algorithm}

\begin{figure*}[t]
  \centering
  \includegraphics[width=\textwidth]{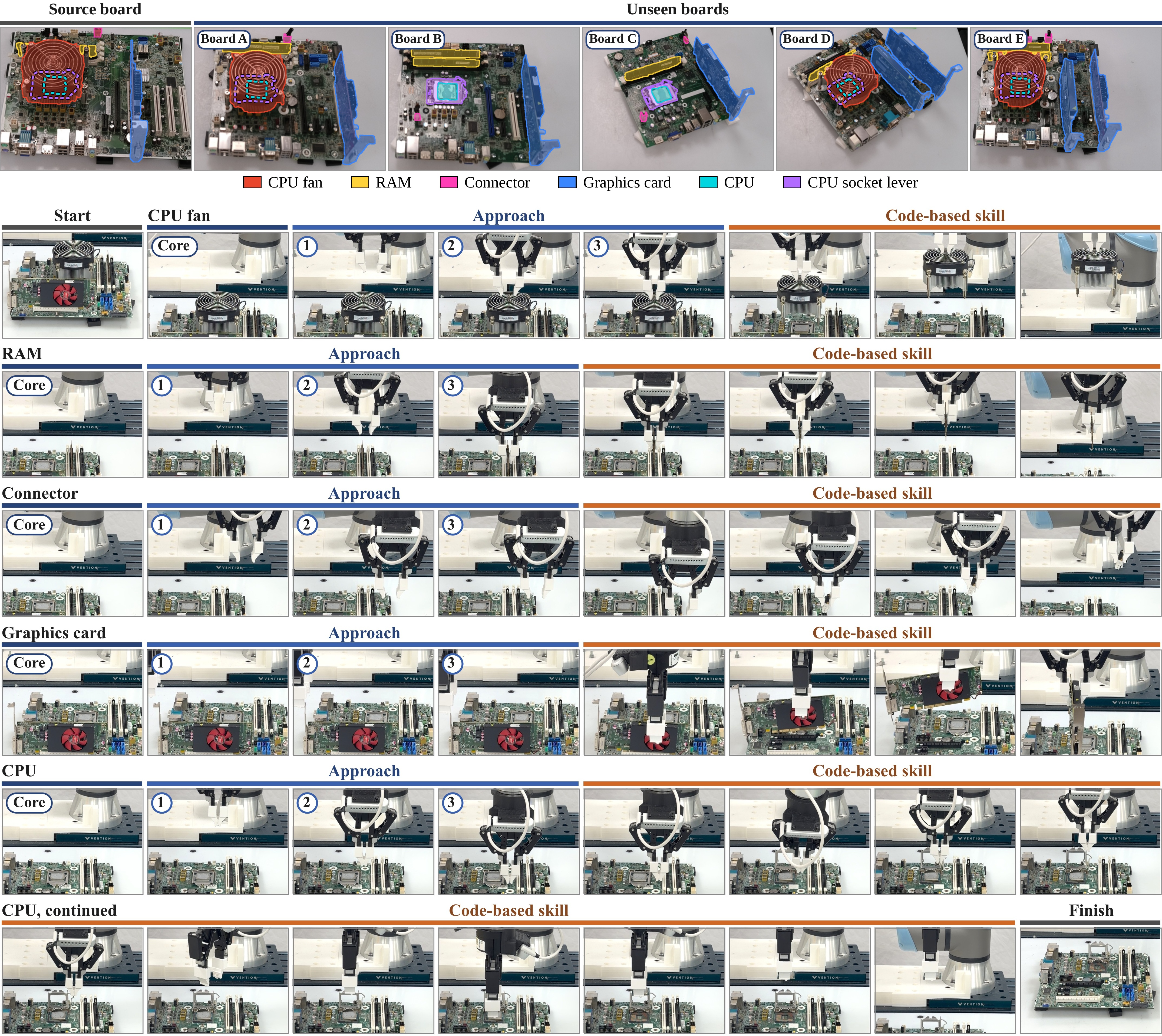}
  \caption{\textbf{Test boards and a complete disassembly.} Top, the source board and the five unseen boards in the view of the side camera, with the tested parts and the CPU socket lever marked by kind. Dashed outlines mark the parts under a mounted CPU fan. Bottom, key frames of the complete disassembly of an unseen board, one row per part, marked by stage: the core Astra (Core), the three decisions of a new Astra in the approach (1 to 3), and the code-based skill, which removes and sorts the part. The last row continues the CPU sequence. Start and Finish show the board before and after the disassembly.}
  \label{fig:boards}\label{fig:disassembly}
\end{figure*}

\providecommand{\stageone}{Online STARS}
\providecommand{\stagetwo}{\sysname{}}
\providecommand{\stagethree}{Offline+ \sysname{}}

\begin{table*}[t]
\caption{Test boards and approach success. Top: success region of each component kind along the jaw opening ($x$), across it ($y$), and vertically ($z$), where the larger connectors have the wider $z$ range. For each board: the number of parts of each kind, marked unseen when the part is not on the source board, and the successful approaches out of trials, with parts of the same kind pooled. Time, including robot motion, and tokens are per successful task. Board E adds Direct Control and two other RSI stages. \stageone{} uses CALIPER after the online practice only, and Offline+ \sysname{} uses it after further offline updates from the test trials of boards A to D.}
\label{tab:boards}
\centering
\setlength{\tabcolsep}{3pt}
\renewcommand{\arraystretch}{1.12}
\begin{tabular*}{\textwidth}{@{\extracolsep{\fill}}ll*{8}{c}@{}}
\toprule
 & & CPU fan & RAM & Connector & Graphics card & CPU & All parts & Time (min) & Tokens \\
\midrule
\multirow{3}{*}{Success region (mm)}
 & $x$ & $\pm1.0$ & $\pm2.0$ & $\pm1.5$ & $\pm7.0$ & $[-2.5,\,0.2]$ & & & \\
 & $y$ & $\pm5.0$ & $\pm31.0$ & $\pm4.0$ & $\pm4.0$ & $\pm1.5$ & & & \\
 & $z$ & $\pm2.7$ & $[-5,\,11]$ & $\pm4.0$ / $[-4,\,6]$ & $\pm6.0$ & $\pm1.5$ & & & \\
\midrule
\multirow{3}{*}{\textbf{Source board}}
 & Parts                        & 1 & 1 & 1 & 1 & 1 & 5 &  &  \\
 & \sysname{}                   & \textbf{10/10} & \textbf{10/10} & \textbf{10/10} & \textbf{10/10} & \textbf{11/11} & \textbf{51/51} & \textbf{1.4} & \textbf{151k} \\
 & Harness with $\pi_{0.5}$     & 0/10 & 3/10 & 0/10 & 6/10 & 0/11 & 9/51 & 5.0 & 546k \\
\midrule
\multirow{3}{*}{\textbf{Board A}}
 & Parts                        & 1 & 1 & 1 (unseen) & 1 & 1 & 5 &  &  \\
 & \sysname{}                   & \textbf{10/10} & \textbf{6/10} & \textbf{7/10} & \textbf{10/10} & \textbf{8/10} & \textbf{41/50} & \textbf{2.6} & \textbf{194k} \\
 & Harness with $\pi_{0.5}$     & 0/10 & 0/10 & 0/10 & 3/10 & 0/10 & 3/50 & 19.7 & 1.68M \\
\midrule
\multirow{3}{*}{\textbf{Board B}}
 & Parts                        & -- & 2 (unseen) & 1 (unseen) & 1 & 1 & 5 &  &  \\
 & \sysname{}                   & -- & \textbf{6/20} & \textbf{4/10} & \textbf{10/10} & \textbf{6/10} & \textbf{26/50} & \textbf{3.9} & \textbf{307k} \\
 & Harness with $\pi_{0.5}$     & -- & 0/20 & 0/10 & 1/10 & 0/10 & 1/50 & 58.5 & 5.07M \\
\midrule
\multirow{3}{*}{\textbf{Board C}}
 & Parts                        & -- & 1 & 2 (1 unseen) & 1 (unseen) & 1 & 5 &  &  \\
 & \sysname{}                   & -- & \textbf{2/10} & \textbf{16/20} & \textbf{7/10} & \textbf{4/10} & \textbf{29/50} & \textbf{3.6} & \textbf{276k} \\
 & Harness with $\pi_{0.5}$     & -- & 0/10 & 0/20 & 1/10 & 0/10 & 1/50 & 58.1 & 5.07M \\
\midrule
\multirow{3}{*}{\textbf{Board D}}
 & Parts                        & 1 & 1 & -- & 2 (1 unseen) & 1 & 5 &  &  \\
 & \sysname{}                   & \textbf{10/10} & \textbf{2/10} & -- & \textbf{14/20} & \textbf{6/10} & \textbf{32/50} & \textbf{3.3} & \textbf{248k} \\
 & Harness with $\pi_{0.5}$     & 0/10 & 1/10 & -- & 0/20 & 0/10 & 1/50 & 61.5 & 5.08M \\
\midrule
\multirow{2}{*}{\textbf{Boards A to D}}
 & \sysname{}                   & \textbf{20/20} & \textbf{16/50} & \textbf{27/40} & \textbf{41/50} & \textbf{24/40} & \textbf{128/200} & \textbf{3.3} & \textbf{249k} \\
 & Harness with $\pi_{0.5}$     & 0/20 & 1/50 & 0/40 & 5/50 & 0/40 & 6/200 & 39.5 & 3.38M \\
\midrule
\multirow{6}{*}{\textbf{Board E}}
 & Parts                        & 1 & 2 (unseen) & 2 (unseen) & 2 & 1 & 8 &  &  \\
 & Direct Control               & 0/10 & 3/20 & 1/20 & 2/19 & 0/10 & 6/79 & 32.5 & 473k \\
 & Harness with $\pi_{0.5}$     & 0/10 & 0/20 & 0/20 & 3/20 & 0/10 & 3/80 & 18.6 & 2.68M \\
 & \stageone                    & 5/10 & 3/20 & 14/20 & \textbf{20/20} & 0/10 & 42/80 & 3.4 & 296k \\
 & \stagetwo                    & \textbf{10/10} & \textbf{6/20} & \textbf{17/20} & 17/20 & 3/10 & 53/80 & \textbf{1.8} & 238k \\
 & \stagethree                  & \textbf{10/10} & \textbf{6/20} & \textbf{17/20} & \textbf{20/20} & \textbf{7/10} & \textbf{60/80} & \textbf{1.8} & \textbf{216k} \\
\bottomrule
\end{tabular*}
\end{table*}

\subsection{Code-based skills from one demonstration}\label{sec:skills}
A code-based skill is inspired by the SOP of one component kind and consists of a fixed sequence of waypoints from the start pose of a part, through its removal, to its release at the sorting place for its kind. To write the skill, the model reads the gripper poses, gripper openings, and RGB views recorded in $D_c$ together with $\mathcal{R}_c$ and selects the frames that become the waypoints. The waypoints of the removal are anchored to the start pose and move with the part, whereas those of the transport and the release are fixed in the robot base frame.

The skill then runs on the robot without a model call. The model tests it from poses on the boundary of the success region and uses the RGB views and the outcome of each test to revise the waypoints until the skill removes and sorts the part in 100\% of these tests. During disassembly, the same skill therefore applies to every part of its kind, and an approach need only end inside this region.

\subsection{CALIPER}\label{sec:caliper}
CALIPER is the library that the model writes for itself to reach the start pose accurately, stored outside the model as notes in words and routines in code (Fig.~\ref{fig:arch}). The notes describe the robot, the cameras, and the component kinds, and the routines compute moves. CALIPER has a short shared section and one section for each component kind.

In place of a camera calibration, CALIPER describes the wrist camera empirically from the model's own motion, for example by the image point about which the view expands when the gripper descends. For ranging, the model reads the same point on the part before and after a measured move, which gives the scale of the image and with it the remaining distance. CALIPER also records where the open fingertip pads lie relative to a feature at the start pose, and how a point matched between the side view and the wrist view gives the lateral travel.

A written criterion limits CALIPER to such transferable knowledge and excludes the coordinates of a part, the height of a part or of a start pose, and the record of an individual trial.

\subsection{Building CALIPER by RSI}\label{sec:rsi}
\textbf{Practice on one source board.} The model builds CALIPER by RSI on the source board (Algorithm~\ref{alg:stars}, lines~\ref{alg:explore} to~\ref{alg:freeze}). It first explores on the robot without a task, relating the measured arm displacement to the changes in its RGB views. From these views, it also writes a task description for each component kind. It then practices approaches with different CPU fans and graphics cards mounted on the board, so that precision does not depend on one part. After each approach, the model assesses the result from its own views, then receives the measured pose error and the number of decisions used as the only feedback, and revises its notes and routines. This online practice has no limit on decisions and produces the initial CALIPER.

\textbf{Self-improvement, audited.} We then limit each approach to three decisions. To bring the longer approaches learned online within this limit, the model updates CALIPER offline. In each update, it draws on many recorded trials at once to revise the notes and routines for each component kind. It then verifies the revision by replay, where a new Astra with the revised CALIPER decides from the recorded views and robot state of a trial, and the pose it would reach is compared with the reference start pose. A revision is kept only if its replays are no worse on the earlier trials and better on the new ones, including the third of the trials held out from every offline update.

The model then practices on the robot again under the same limit and adjusts CALIPER as new errors appear, and the next offline update checks that these online revisions have not degraded earlier performance. These online and offline rounds repeat until the offline result is satisfactory for the whole of CALIPER, with improvement on new trials and no decline on earlier ones, and the model successfully finishes the online tests. After each online and offline round, Claude Fable 5.2, the second frontier model, audits CALIPER and how it was produced against the criterion of Section~\ref{sec:caliper}, and CALIPER is frozen after the final check.

\begin{figure*}[t]
  \centering
  \includegraphics[width=\textwidth]{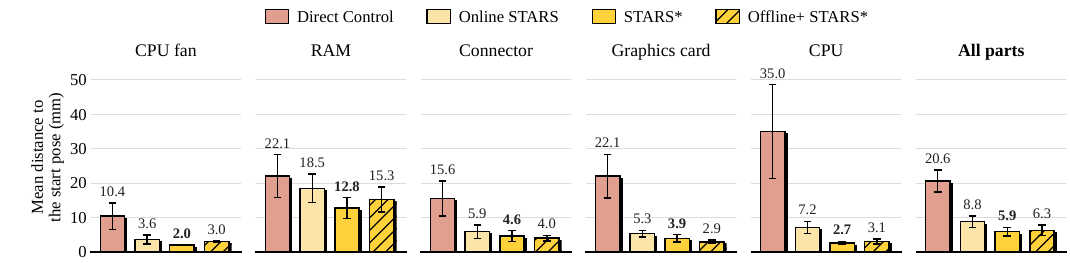}
  \caption{\textbf{Precision on board E.} Mean distance from the final gripper pose to the start pose, for each component kind and for all parts. Error bars show 95\% confidence intervals.}
  \label{fig:precision}
\end{figure*}

\begin{figure*}[t]
  \centering
  \includegraphics[width=\textwidth]{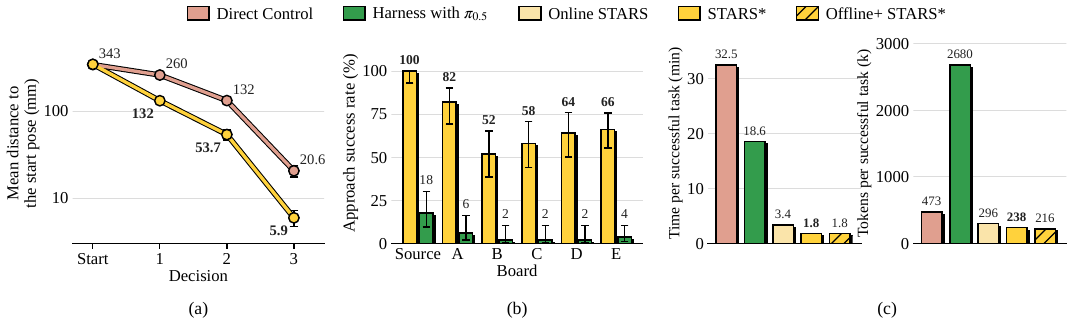}
  \caption{\textbf{Approach results.} (a) Mean distance to the start pose on board E at the start and after each of the three decisions. (b) Approach success rate on each board. (c) Time and tokens per successful task on board E. Error bars show 95\% confidence intervals.}
  \label{fig:charts}
\end{figure*}

\subsection{Agentic disassembly of a board}\label{sec:disassembly}
With the code-based skills and the frozen CALIPER, the core Astra orchestrates the disassembly of a board within one continuous session (Algorithm~\ref{alg:stars}, lines~\ref{alg:core} to~\ref{alg:check}). From views at the home pose, it expands the prescribed order of component kinds into a list with one sentence per part and rotates the gripper to align with the board (Fig.~\ref{fig:arch}).

For each part, a new Astra receives the task description of its component kind, the frozen CALIPER, the list, and a record of the parts already removed. It is also given a clearance height above every part, drawn at random for each trial so that it reveals no depth. Following CALIPER, the new Astra makes at most three decisions. It first matches a point on a feature of the part between the side and wrist views and moves the gripper above it, at or above the clearance height, and then descends vertically to a pose close to the part from which the feature is still readable. The displacement of this feature in the wrist view, relative to the measured displacement of the gripper, gives the remaining distance, with which the last decision centers the pads and lowers the open gripper to the start pose. The code-based skill then starts from this final pose, and the core Astra checks the result and proceeds to the next part.

\section{Experiments}\label{sec:exp}

\subsection{Setup and baselines}\label{sec:setup}
The platform is a UR5e with a Robotiq 2F-85 gripper and extended fingers, a fixed side RGB camera, and an inclined wrist RGB camera. GPT-6.2 Astra runs at the \emph{xhigh} level of reasoning effort. For comparison, Direct Control uses the same frontier model, views, robot state, moves, and task descriptions without CALIPER. It has the same limit of three decisions and transfers control to the same code-based skill. In Harness with $\pi_{0.5}$, the first two decisions are the same as in \sysname{}, and control is then transferred to the VLA $\pi_{0.5}$. This VLA is fine-tuned on source-board data of the last segment of the approach and completes this segment autonomously.

\subsection{Protocol and metrics}\label{sec:protocol}
We evaluate \sysname{} and Harness with $\pi_{0.5}$ on the source board at a new placement and on four unseen boards, A to D, placed at random (Fig.~\ref{fig:boards}, Table~\ref{tab:boards}). Boards A to D contain parts that are not on the source board, and boards C and D are rotated by a random angle.

We also evaluate both methods on a fifth unseen board, E, which carries eight parts and is placed at random. On this board, we add Direct Control to compare the same model with and without CALIPER, and two other RSI stages, Online STARS and Offline+ \sysname{}, to follow how CALIPER improves. Online STARS uses the initial CALIPER from the online practice alone, which had no limit on decisions. For Offline+ \sysname{}, the model revises the frozen CALIPER offline from the recorded test trials of boards A to D. All three stages are tested under the same limit of three decisions.

At each placement, we run 10 trials for each part without intervention, starting from three initial arm poses that are set at random and kept the same for all parts. We report the approach success rate across all parts of each board, the mean distance from the final gripper pose to the start pose, the success rate of the code-based skill after each successful approach, and the time and tokens per successful task, including those spent on failed attempts.

\subsection{Results}\label{sec:status}
\textbf{Source and unseen boards.} With the frozen CALIPER, \sysname{} reaches the success region in 100\% of approaches across the five component kinds on the source board at a new placement, whereas Harness with $\pi_{0.5}$ reaches 18\%, all on RAM and the graphics card (Fig.~\ref{fig:charts}b, Table~\ref{tab:boards}). On the five unseen boards, which are not in the VLA's fine-tuning data, \sysname{} still succeeds in 64.6\% of approaches, compared with 3.2\% for Harness with $\pi_{0.5}$. It succeeds in more than half of the approaches on each of these boards, including the rotated boards C and D, and it also reaches parts that are not on the source board, such as the connectors on boards A and B and the graphics card on board C. CALIPER, written on one board, thus transfers to unseen boards. Since the code-based skill removed and sorted the part after every successful approach, the disassembly of a whole board is completed whenever its approaches succeed, as on the unseen board in Fig.~\ref{fig:disassembly}.

\textbf{The same model with and without CALIPER.} On board E, \sysname{} reaches the success region in 66.2\% of approaches, compared with 7.6\% for Direct Control and 3.8\% for Harness with $\pi_{0.5}$. Without CALIPER, the same model thus lacks the precision to end inside the success region. CALIPER improves this precision from the first decision, after which the gripper is already as close to the start pose as Direct Control brings it in two (Fig.~\ref{fig:charts}a), and the mean final distance falls from 20.6\,mm with Direct Control to 5.9\,mm with \sysname{} (Fig.~\ref{fig:precision}). Under the same limit of three decisions, \sysname{} also needs 94\% less time and 50\% fewer tokens per successful task than Direct Control (Fig.~\ref{fig:charts}c).

\textbf{Stages of RSI.} Across the stages of RSI, the approach success rate on board E rises from 52.5\% with Online STARS to 66.2\% with \sysname{} and 75.0\% with Offline+ \sysname{}. Online practice alone is therefore not sufficient, and combining it with offline updates raises the overall success rate, while the gripper also ends closer to the start pose (Fig.~\ref{fig:precision}) at a lower cost per successful task (Table~\ref{tab:boards}). The success rate rises most for the CPU fan and the CPU, whereas RAM modules remain the most difficult to reach, with a success rate of only 30\% even after the further offline updates. The last decision relies on the wrist view close to the part, where a RAM module is difficult to distinguish, so such thin and visually unclear parts remain a challenge.

\section{Conclusion}\label{sec:conclusion}
\sysname{} brings the recursive self-improvement of a frontier model to a precise industrial task on a real robot, without simulation or weight updates. While practicing on one source board, GPT-6.2 Astra uses RGB views, the robot state, and measured pose errors to write CALIPER, a library that describes how to measure and move with the robot and its cameras. Claude Fable 5.2 audits this process, and a new Astra uses the frozen CALIPER on unseen boards at new placements to reach the start pose of the code-based skills. We conclude that a frontier model can be used directly for its ability to generalize to unseen products, and that RSI on the real task makes this generalization precise. This precision comes from the library that the model writes for itself, since the same model without it rarely ends inside the success region. Building CALIPER takes both online practice and offline updates, and combining them raised the approach success rate on an unseen board from 52.5\% with online practice alone to 75.0\%. Thin and visually unclear parts such as RAM remain the main open problem. Future work will address them, shorten the approach to one decision, and extend \sysname{} to other EoL products.

\bibliographystyle{plainnat}
\bibliography{references}

\end{document}